\documentclass[10pt,twocolumn,letterpaper]{article}
\usepackage[T1]{fontenc}
\usepackage[pagenumbers]{cvpr}

\usepackage{cuted} 

\usepackage{currfile} 

\usepackage{caption} 

\definecolor{cvprblue}{rgb}{0.21,0.49,0.74}
\usepackage[breaklinks,colorlinks,allcolors=cvprblue]{hyperref}
\hypersetup{pdftitle={When Vision Falters: Vision-Language-Action Control for Indoor UAVs},pdfauthor={Zhouyi Zheng, Yaoyang Xu, Hongde Shen, Xin Ge, Bi Yuanjie, Yong-Sheng Huang}}
\title{When Vision Falters: Vision-Language-Action Control for Indoor UAVs}
\author{%
  Zhouyi Zheng\textsuperscript{1}\quad Yaoyang Xu\textsuperscript{2}\quad Hongde Shen\textsuperscript{1}\quad Xin Ge\textsuperscript{2}\quad Bi Yuanjie\textsuperscript{2}\quad Yong-Sheng Huang\textsuperscript{2} \\
  \textsuperscript{1}Northwest Polytechnical University\qquad \textsuperscript{2}Sun Yat-sen University
}
\begin{document}
\maketitle
\begin{abstract}
In indoor applications such as inspection and search, unmanned aerial vehicles (UAVs) need to execute precise flight maneuvers following language instructions. However, visual degradation can weaken spatial and motion cues in observations, affecting the instruction-following accuracy and trajectory quality of vision-language-action (VLA) models. To mitigate this issue, we draw on cross-frame relationships in visual sequences and introduce the prediction of future correspondence distributions as an auxiliary task for action learning. Our method represents similarities between local features across frames as correspondence distributions, preserving relative similarity information among multiple candidate matches within each neighborhood. The auxiliary prediction objective is jointly optimized with the action prediction objective. We evaluate the method on IndoorUAV-VLA under different types and severity levels of visual degradation. The experimental results show the method's potential for improving indoor UAV control under degraded visual conditions.
\end{abstract}

\section{Introduction}
\label{sec:introduction}

Indoor unmanned aerial vehicles (UAVs) must translate language instructions into precise movements through three-dimensional spaces~\cite{liu2026indooruav}. Vision-language-action (VLA) models such as RT-2~\cite{zitkovich2023rt2} and OpenVLA~\cite{kim2025openvla} transfer pretrained visual and linguistic representations to robot action prediction, while $\pi_0$ couples a vision-language backbone with flow matching for continuous control~\cite{black2025pi0}. Yet the visual evidence needed to execute an instruction can be unreliable: low illumination obscures local detail, motion blur weakens spatial boundaries, and changing visibility or repetitive textures complicate the interpretation of scene motion. These conditions can leave useful cues only partially resolved. Learning to act from such observations requires representations that retain the available spatial and motion information even when the evidence does not support a unique interpretation.

Visual sequences offer supervision beyond action labels through future-observation and motion prediction~\cite{wu2024gr1,zhong2025flowvla}. For unreliable observations, we focus on the information retained when constructing temporal supervision. Within a local neighborhood, multiple locations in a subsequent frame may be plausible matches for the same current-frame location, with different relative strengths. Selecting only the strongest match discards these distinctions and assigns no target support to plausible alternatives. We therefore study distributions over local correspondence candidates as auxiliary supervision, preserving the relative support for competing matches to guide action representation learning under unreliable visual observations.

Biological accounts of probabilistic perception motivate our approach. Probabilistic models of motion perception describe the range of velocities compatible with ambiguous local image measurements~\cite{weiss2002motion}, while probabilistic population coding provides a theoretical account of how neural populations can represent and combine uncertain sensory information~\cite{ma2006bayesian}. These accounts inspire us to preserve multiple supported interpretations before committing to a single estimate. We apply this principle to cross-frame correspondence supervision. Scene geometry and camera motion jointly constrain cross-frame relations, linking them to spatial and motion cues relevant to UAV control. Preserving the relative support among correspondence candidates can therefore retain structured information that hard assignments discard. Our hypothesis is that learning to predict this structure helps shape representations shared with action learning, allowing partially informative visual evidence to contribute to control.

We introduce \textbf{AmbiCo} (Ambiguity-Preserving Correspondence Supervision), an auxiliary supervision framework for VLA learning. Building on $\pi_0$~\cite{black2025pi0}, AmbiCo uses an exponential-moving-average teacher to encode sampled frames from demonstration sequences under the same visual degradation condition. Local feature similarities between successive sampled frames define a distribution over candidate correspondences. A student relation head predicts these distributions from the policy's available observations, and a masked distribution-matching objective is optimized jointly with the action flow-matching objective. The relation loss is backpropagated to update the network parameters shared with action prediction, so the shared representation receives supervision from both action prediction and cross-frame correspondence prediction. Future frames are used only to construct training targets; the teacher and auxiliary prediction head are removed for deployment.

To study this design systematically, we construct a visual-degradation training and evaluation setting on IndoorUAV-VLA~\cite{liu2026indooruav}. It combines clean and degraded observations during training and evaluates low illumination, motion blur, and noise under low illumination at three severity levels. This yields nine degraded test conditions under a common task evaluation protocol. We assess navigation success and trajectory alignment across degradation types and severities. AmbiCo achieves a success rate (SR) of 38.19\% and a normalized dynamic time warping (nDTW) score of 10.01 under clean observations, with corresponding equal-weight averages of 36.85\% and 9.91 across the nine degraded conditions. Its Clean scores and average degraded scores exceed those of Seq2Seq, CMA, OpenVLA, and $\pi_0$ LoRA on both metrics.

Our contributions are threefold:
\begin{itemize}
    \item We propose AmbiCo, a VLA auxiliary objective inspired by probabilistic perception that preserves local cross-frame correspondence distributions derived from teacher feature similarities. By retaining the relative support for individual candidates, it supervises representations shared with action prediction; future observations are used only to construct training targets.
    \item We construct a visual-degradation protocol on IndoorUAV-VLA that combines clean/degraded training with evaluation across three corruption types and three severity levels, and separately tests two degradation types excluded from task-specific fine-tuning.
    \item On IndoorUAV-VLA, AmbiCo improves mean SR and nDTW over $\pi_0$ LoRA across the nine degraded conditions in each of three training seeds. It also achieves higher nDTW in all four evaluated conditions involving degradation types excluded from fine-tuning.
\end{itemize}

\section{Related Work}
\label{sec:related}

\paragraph{UAV Vision-Language-Action Models.}
UAV VLA models connect visual and linguistic inputs to flight control. AutoFly combines RGB observations, pseudo-depth features, and language to predict velocity commands under coarse positional or directional guidance~\cite{sun2026autofly}. Navigation benchmarks span outdoor instruction following with discrete movement primitives in AerialVLN~\cite{liu2023aerialvln} and continuous indoor navigation in IndoorUAV~\cite{liu2026indooruav}. Complementing these task settings, RobustNav evaluates embodied navigation under visual and dynamics corruptions~\cite{chattopadhyay2021robustnav}. Building on $\pi_0$~\cite{black2025pi0}, we study action learning on IndoorUAV with clean and degraded visual observations. Our focus is auxiliary supervision that retains local temporal evidence when visual observations are unreliable.

\paragraph{Future and Motion Supervision.}
Prior work connects visual prediction to action learning through joint prediction, predictive conditioning, or latent alignment. GR-1 jointly predicts future images and actions~\cite{wu2024gr1}, while CoT-VLA and Video Prediction Policy condition control on generated subgoals and predictive video features, respectively~\cite{zhao2025cotvla,hu2025vpp}. Latent-alignment methods supervise internal policy representations. FLARE aligns future-token features in a diffusion transformer with future observation embeddings~\cite{zheng2025flare}, and PHR-VLA predicts temporal differences of frozen visual features through a training-only auxiliary head~\cite{soleymanzadeh2026phrvla}. Motion-oriented targets include optical flow for visual pretraining in FlowVLA~\cite{zhong2025flowvla} and future robot-region distributions for interaction grounding in MotionWeave, whose temporal interaction features feed action prediction~\cite{wang2026motionweave}. AmbiCo also uses training-only auxiliary supervision, but predicts distributions over local cross-frame matches rather than future embeddings or their temporal differences. The correspondence loss updates parameters shared with the action objective, without feeding predicted relations into action generation.

\paragraph{Correspondence and Distributional Supervision.}
Probabilistic correspondence provides a basis for learning from visual sequences. Contrastive Random Walk (CRW) composes similarity-based transition probabilities and enforces cycle consistency to learn correspondence representations~\cite{jabri2020crw}. Soft-target distillation likewise transfers information through relative probabilities beyond the strongest label~\cite{hinton2015distilling}. These precedents motivate examining what information a correspondence target preserves. A hard argmax target retains only the strongest match; uniform smoothing gives alternatives support without preserving their individual similarity scores. AmbiCo constructs a local candidate distribution from an EMA teacher's cross-frame feature similarities, retaining candidate-specific relative support as auxiliary supervision for action learning. This target formulation motivates comparisons with hard assignments and entropy-matched smoothing to study the value of evidence-dependent candidate weights.

\section{Method}
\label{sec:method}
\begin{figure*}[t]
    \centering
    \includegraphics[width=\textwidth]{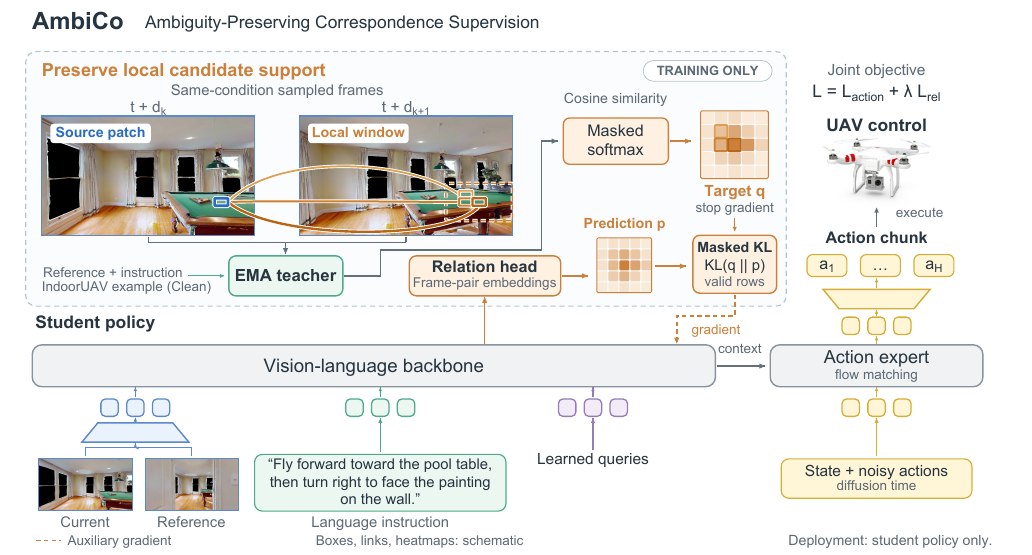}
    \caption{\textbf{Overview of AmbiCo.} An EMA teacher encodes demonstration frames under the same visual condition. Local similarities between successive sampled frames define a target distribution $q$ over local correspondence candidates. The student predicts $p$ from shared query features and frame-pair embeddings. Masked forward KL supplies auxiliary gradients to parameters shared with action learning. Future frames are used only for training targets; the teacher and relation head are removed for deployment. Scene images are clean IndoorUAV demonstration frames; boxes, links, and heatmaps are schematic.}
    \label{fig:ambico-method}
\end{figure*}

\subsection{Task and Overview}
\label{sec:method-overview}
Our task is to control a UAV using visual inputs and language instructions. Specifically, at time $t$, the policy receives a current image $I_t$, an available reference image $R_t$, a language instruction $\ell$, and the UAV state $s_t$. We denote these inputs by $x_t=(I_t,R_t,\ell,s_t)$ and the demonstrated action chunk by $A_t\in\mathbb{R}^{H\times d_a}$, with horizon $H$ and action dimension $d_a$. Building on $\pi_0$~\cite{black2025pi0}, the policy uses a vision-language backbone and a flow-matching action expert to generate continuous actions.

AmbiCo adds correspondence prediction as auxiliary supervision (\cref{fig:ambico-method}). Following the principle of retaining supported alternatives under ambiguous visual evidence, an EMA teacher constructs distributions over local cross-frame matches. A student relation head predicts these distributions from query features shared with action prediction. The correspondence and action objectives jointly train the shared network. Demonstration frames after $t$ are available only to the target-construction branch during training; the policy acts from $x_t$ at deployment.

\subsection{Ambiguity-Preserving Correspondence Targets}
\label{sec:method-targets}
\paragraph{Future Supervision Extraction.}
For each training example, we sample demonstration frames at offsets $0=d_0<\cdots<d_K$. We then form $K$ adjacent sampled frame pairs, $(t+d_k,t+d_{k+1})$ for $k=0,\ldots,K-1$, including pairs in which both frames are in the future. All sampled demonstration frames share the episode's visual degradation condition. Conditioned on the reference-image context and the language instruction, we encode each time step independently using the same frozen teacher weights. For the sampled frame at time $t+d_k$, we extract its corresponding image-token features from the final output of the teacher's vision-language network. We denote the vector at feature-grid location $u$ by $F_k(u)\in\mathbb{R}^{D}$ and L2-normalize valid vectors to obtain $\hat F_k(u)$ for subsequent cross-frame similarity computation.

\paragraph{Local candidate support.}
For each source location $u$ in sampled frame $k$, we consider candidate locations $u+\delta$ in the next sampled frame. The candidate set $\mathcal C=\{-r,\ldots,r\}^2$ contains the same $(2r+1)^2$ spatial offsets for all samples, adjacent sampled frame pairs, and source locations, with $r$ measured in feature-grid cells. For a specific sample $b$, adjacent sampled frame pair $k$, and source location $u$, let $i=(b,k,u)$. Its valid candidate set $\mathcal C_i\subseteq\mathcal C$ retains only offsets with an in-bounds destination $u+\delta$ and valid source and target features. A feature is valid if its frame is available, its image patch is marked valid, all components are finite, and its pre-normalization L2 norm is finite and greater than $10^{-6}$. Thus, $\mathcal C$ defines the common local search neighborhood, whereas $\mathcal C_i$ specifies the usable candidates for that source. For $\delta\in\mathcal C_i$, we compute cosine scores $c_i(\delta)=\hat F_k(u)^\top\hat F_{k+1}(u+\delta)$ and apply softmax over the valid candidate set:
\begin{equation}
    q_i(\delta)=
    \frac{\exp(c_i(\delta)/\tau)}
    {\sum_{\delta'\in\mathcal C_i}\exp(c_i(\delta')/\tau)},
    \quad \delta\in\mathcal C_i,
    \label{eq:teacher-target}
\end{equation}
where $\tau>0$ is the temperature controlling the concentration of the target distribution, with zero mass outside $\mathcal C_i$. If a source location has no valid candidates ($\mathcal C_i=\varnothing$), it is excluded from correspondence supervision. A missing intermediate sampled frame consequently invalidates the two adjacent sampled frame pairs that contain it, while the example remains available for action supervision. Teacher features, targets, and validity masks are detached from gradient computation.

This target retains the relative support for individual alternatives alongside the strongest candidate. Preserving ambiguity means retaining the relative candidate probabilities supported by feature similarities: when several candidates have relatively strong support and similar feature scores, probability is spread across them; when one candidate has a much higher score, probability can concentrate on that candidate. The candidates describe local visual correspondences, not alternative action sequences.

\subsection{Joint Correspondence and Action Learning}
\label{sec:method-learning}
\paragraph{Student prediction.}
The student encodes the current and reference images and the instruction together with $Q$ learned query tokens. Let $h_j\in\mathbb{R}^{D}$ denote the output of query $j$. For adjacent sampled frame pair $k$, a learned embedding $e_k$ identifying the pair is added to each query feature, and a shared relation head $g_\phi$ produces $|\mathcal C|$ logits. The head comprises layer normalization, a linear layer, GELU, and an output projection. We arrange the relation logits $g_\phi(h_j+e_k)$ in query-token order to form a two-dimensional score map for each candidate, then bilinearly upsample these maps to the spatial resolution of the teacher features. Writing the resulting logits as $z_i(\delta)$, the distribution used for supervision is
\begin{equation}
    p_i(\delta)=\frac{\exp z_i(\delta)}
    {\sum_{\delta'\in\mathcal C_i}\exp z_i(\delta')},
    \quad \delta\in\mathcal C_i.
    \label{eq:student-distribution}
\end{equation}
The target-derived mask is applied only when evaluating the loss. The query features do not attend to future frames, teacher targets, validity masks, or the state and noisy-action suffix.

\paragraph{Distribution matching.}
Let $\mathcal V=\{i:\mathcal C_i\neq\varnothing\}$ collect all source locations with at least one valid candidate across the batch and all adjacent sampled frame pairs. We minimize the relation loss $\mathcal L_{\mathrm{rel}}$. This loss is defined as masked forward KL:
\begin{equation}
    \mathcal L_{\mathrm{rel}}=
    \frac{1}{\max(1,|\mathcal V|)}
    \sum_{i\in\mathcal V}\sum_{\delta\in\mathcal C_i}
    q_i(\delta)\log\frac{q_i(\delta)}{p_i(\delta)}.
    \label{eq:relation-loss}
\end{equation}
Each valid source location contributes equally. If no source location in the batch has a valid candidate, the relation loss is zero. For a fixed target and valid candidate set, the derivative of the KL divergence at source location $i$ with respect to $z_i(\delta)$ is $p_i(\delta)-q_i(\delta)$. Retaining $q_i$ therefore preserves candidate-specific supervision beyond the winning match; hardening the target would set this target support to zero for every nonwinning candidate.

\paragraph{Joint action objective.}
For flow matching, we sample Gaussian noise $\epsilon$ and a flow time $\eta$, and interpolate $A_t^\eta=(1-\eta)A_t+\eta\epsilon$. The action expert predicts the velocity $v_\theta(A_t^\eta,\eta,x_t)$ with objective
\begin{equation}
    \mathcal L_{\mathrm{action}}=
    \mathbb E\!\left[
    \frac{\|v_\theta(A_t^\eta,\eta,x_t)-(\epsilon-A_t)\|_F^2}
    {H d_a}\right].
    \label{eq:action-loss}
\end{equation}
The expectation is over training examples, noise, and flow time. We optimize
\begin{equation}
    \mathcal L=\mathcal L_{\mathrm{action}}
    +\lambda_{\mathrm{rel}}\mathcal L_{\mathrm{rel}}.
    \label{eq:joint-loss}
\end{equation}
Here, $\lambda_{\mathrm{rel}}$ denotes the weight of the relation loss in the joint objective. The relation objective updates the query features and trainable backbone parameters shared with action prediction. This gives the shared representation supervision from both demonstrated actions and correspondence distributions between adjacent sampled frames. Predicted correspondence probabilities are not passed to the action expert or injected into its context cache; their contribution to action learning is through the auxiliary gradients.

\subsection{Training and Deployment}
\label{sec:method-deployment}
After loading pretrained weights into the student and initializing its adapters, we initialize the teacher by copying the student's parameters for target feature extraction, including those of the visual encoder, its projection, and the relevant vision-language adapters. These teacher parameters are then updated by EMA using the corresponding student parameters. Frozen backbone parameters are shared by the teacher and student and remain unchanged. After each successful optimizer update $n$, these teacher parameters are updated as
\begin{equation}
    \bar\theta^{\nobreak(n+1)}=
    \mu\bar\theta^{\nobreak(n)}+(1-\mu)\theta_{\mathrm{enc}}^{\nobreak(n+1)},
    \label{eq:teacher-update}
\end{equation}
where $\theta_{\mathrm{enc}}$ denotes the corresponding student parameters and $\mu\in[0,1)$ is the EMA decay coefficient. EMA is applied to the stored adapter parameters as well as the other mutable encoder parameters. Each iteration constructs targets with the current teacher, evaluates both student objectives, updates the student, and then updates the teacher once.

At deployment, we remove the EMA teacher, frame-pair embeddings, and relation head. The trained student retains its observation encoder, learned queries, and action expert, and generates action chunks using the flow sampler from available observations and state. No demonstration future or correspondence target is required during control.

\section{Experiments}
\label{sec:experiments}

\begin{figure*}[t]
\centering
\includegraphics[width=0.79\textwidth]{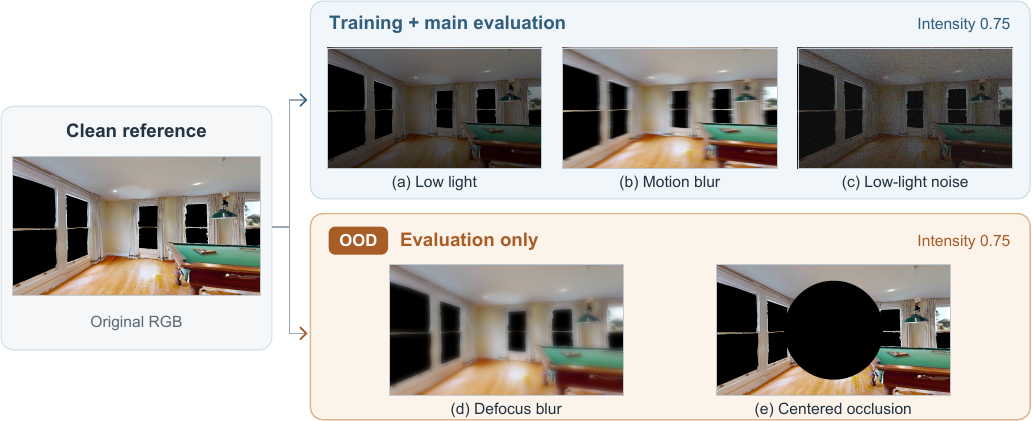}
\caption{Same-frame degradation examples, all at intensity $0.75$. Top: training and main-evaluation corruption types. Bottom: evaluation-only OOD types; defocus blur and centered occlusion are excluded from task fine-tuning.}
\label{fig:degradation-examples}
\end{figure*}

\subsection{Degradation Protocol and Experimental Setup}
\label{sec:experimental-setup}
\paragraph{Task and training.}
We fine-tune on IndoorUAV demonstrations and evaluate 9,358 fixed VLA test episodes per condition~\cite{liu2026indooruav}. AmbiCo starts from pretrained $\pi_0$~\cite{black2025pi0} and uses AdamW for 30,000 updates with effective batch size 64. The learning rate warms up for 1,000 updates to $2.5\times10^{-5}$, then follows cosine decay to $2.5\times10^{-6}$. We evaluate the final checkpoint.

\paragraph{Evaluation rollout.}
We evaluate simulator rollouts with visual feedback, starting from each episode's annotated pose. The reference $R_t$ is the recorded RGB image at the episode start and remains fixed. Each prediction uses the current rendered image, position and yaw, reference image, and instruction. We directly set the simulator pose to the position and yaw from the tenth predicted action, then render a new image before predicting again. The successive poses form the predicted trajectory. Rollouts stop when position and yaw errors relative to the annotated goal fall below $0.1\,\mathrm{m}$ and $\pi/6$, respectively, or after 12 predictions. These termination thresholds are distinct from the scoring rules below.

\paragraph{Degradation protocol.}
During fine-tuning, each episode is assigned Clean with probability $1/2$, or low light, motion blur, or low-light noise with probability $1/6$ each, using RGB corruptions~\cite{jiang2026navtrust}. Clean uses original RGB; corrupted episodes use intensity $0.75$. The condition is fixed within an episode and applied before preprocessing to current, reference, and AmbiCo's sampled target images. Evaluation uses the same episodes across methods under Clean and all nine corruption--intensity combinations ($0.50$, $0.75$, $0.90$). Figure~\ref{fig:degradation-examples} illustrates these conditions and the unseen types in Section~\ref{sec:unseen-degradations}.

\paragraph{Comparison methods.}
We compare AmbiCo with conventional navigation policies Seq2Seq and CMA~\cite{liu2026indooruav}, pretrained OpenVLA~\cite{kim2025openvla}, and the action-supervised $\pi_0$ LoRA baseline (Table~\ref{tab:main-results}). AmbiCo and $\pi_0$ LoRA use degradation-mixed training and the same Clean and nine degraded test conditions.

\paragraph{Evaluation metrics.}
We report success rate (SR) and normalized dynamic time warping (nDTW), with angular differences wrapped modulo $2\pi$. An episode is successful when the distance between the predicted and reference endpoints is below $0.5\,\mathrm{m}$ and their minimum circular yaw difference is below $\pi/4$. Following IndoorUAV~\cite{liu2026indooruav}, nDTW measures trajectory alignment by combining three-dimensional position and yaw-angle scores, weighted by reference path length and cumulative rotation. We also report the unweighted mean across the nine degraded conditions, excluding Clean. Absolute degraded performance and changes relative to Clean are analyzed separately.

\begin{table*}[t]
\centering
\small
\caption{Main comparison under clean and degraded observations. AmbiCo achieves higher SR and nDTW than $\pi_0$ LoRA under Clean and on average across the nine degraded conditions. Each degradation type averages three intensities; All degraded averages all nine conditions and excludes Clean. $\Delta$ is AmbiCo minus $\pi_0$ LoRA, computed before rounding. Bold scores indicate the higher value between AmbiCo and $\pi_0$ LoRA.}
\label{tab:main-results}
\begin{tabular*}{\textwidth}{@{\extracolsep{\fill}}l*{10}{r}@{}}
\hline
Method & \multicolumn{2}{c}{Clean} & \multicolumn{2}{c}{Low light} & \multicolumn{2}{c}{Motion blur} & \multicolumn{2}{c}{Low-light noise} & \multicolumn{2}{c}{All degraded} \\
 & SR $\uparrow$ & nDTW $\uparrow$ & SR $\uparrow$ & nDTW $\uparrow$ & SR $\uparrow$ & nDTW $\uparrow$ & SR $\uparrow$ & nDTW $\uparrow$ & SR $\uparrow$ & nDTW $\uparrow$ \\
\hline
Seq2Seq & 11.78 & 7.11 & 9.70 & 6.29 & 9.10 & 7.56 & 9.10 & 6.25 & 9.30 & 6.70 \\
CMA & 12.33 & 6.25 & 9.12 & 6.03 & 9.45 & 5.44 & 8.73 & 5.07 & 9.10 & 5.52 \\
OpenVLA & 22.34 & 7.34 & 19.93 & 8.51 & 21.20 & 8.12 & 19.06 & 7.40 & 20.06 & 8.01 \\
$\pi_0$ LoRA & 37.42 & 9.75 & 36.72 & 9.60 & 37.13 & 9.66 & \textbf{36.14} & 9.44 & 36.67 & 9.57 \\
\textbf{AmbiCo} & \textbf{38.19} & \textbf{10.01} & \textbf{37.45} & \textbf{10.00} & \textbf{37.21} & \textbf{10.09} & 35.89 & \textbf{9.65} & \textbf{36.85} & \textbf{9.91} \\
\hline
$\Delta$ (AmbiCo $-$ $\pi_0$ LoRA) & $+0.77$ & $+0.26$ & $+0.73$ & $+0.40$ & $+0.07$ & $+0.43$ & $-0.25$ & $+0.21$ & $+0.19$ & $+0.35$ \\
\hline
\end{tabular*}
\end{table*}

\subsection{Main Results}
\label{sec:main-results}
Table~\ref{tab:main-results} summarizes performance under Clean and the three degradation types. Each type-specific score is averaged equally over its three intensities, and the overall degraded score is the equal-weight mean across all nine degraded conditions.

\paragraph{Overall performance.}
AmbiCo achieves an average SR of 36.85\% and an nDTW score of 9.91 across the nine degraded conditions, compared with 36.67\% and 9.57 for $\pi_0$ LoRA. The corresponding gains are 0.19 percentage points in SR and 0.35 points in nDTW. Under Clean, AmbiCo achieves 38.19\% SR and 10.01 nDTW, exceeding $\pi_0$ LoRA by 0.77 percentage points and 0.26 points, respectively. The complete method thus achieves higher aggregate scores under both clean and degraded observations.

\paragraph{Results by degradation type.}
AmbiCo obtains higher mean nDTW scores for all three degradation types, with gains of 0.40, 0.43, and 0.21 points under low light, motion blur, and low-light noise, respectively. Mean SR increases by 0.73 percentage points under low light and 0.07 percentage points under motion blur, while decreasing by 0.25 percentage points under low-light noise. The reported trajectory-alignment score therefore improves across all three categories, whereas the success-rate benefit depends on the degradation type.
\paragraph{Comparison with Seq2Seq, CMA, and OpenVLA.}
Across the nine degraded conditions, AmbiCo exceeds Seq2Seq and CMA by 27.55 and 27.75 percentage points in average SR, and by 3.21 and 4.39 points in average nDTW, respectively. OpenVLA achieves higher SR and nDTW than both baselines for each degradation type. Relative to OpenVLA, AmbiCo improves average SR by 16.79 percentage points and average nDTW by 1.90 points. Its SR advantage spans 16.01--17.52 percentage points across the three degradation types, while its nDTW advantage spans 1.49--2.25 points. The largest nDTW gap occurs under low-light noise, where AmbiCo achieves 9.65 versus 7.40 for OpenVLA.

\begin{figure*}[t]
\centering
\includegraphics[width=\textwidth]{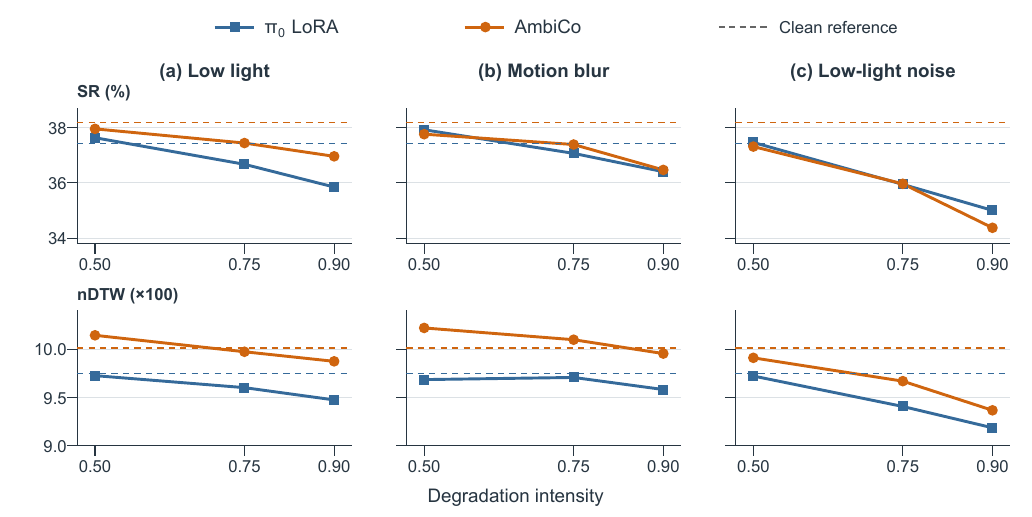}
\caption{Performance across degradation intensities. Columns show low light, motion blur, and low-light noise; rows show SR and nDTW. Dashed lines indicate each method's Clean reference in the corresponding color. The curves use the same evaluation results summarized in Table~\ref{tab:main-results}.}
\label{fig:degradation-intensity}
\end{figure*}

\subsection{Relation Target Comparisons}
\label{sec:target-ablations}
We compare four variants with different correspondence-supervision targets (Table~\ref{tab:target-ablations}).

\paragraph{Comparison variants.}
\textbf{Action-only} optimizes the action objective without correspondence supervision. \textbf{One-hot} replaces each teacher correspondence distribution with a one-hot target at its highest-probability valid candidate. \textbf{Smooth} mixes this one-hot target with a uniform distribution over valid candidates, choosing the mixing coefficient separately for each target row to match the entropy of the original teacher distribution. Its non-maximal valid candidates therefore receive equal weights. \textbf{AmbiCo} retains the original teacher distribution, including the relative support assigned to alternative candidates by visual feature similarity.

\paragraph{Strictly controlled setup.}
All four variants use the same training data, degradation mixture, pretrained policy initialization, optimizer, and training budget. One-hot, Smooth, and AmbiCo additionally share the relation-head architecture and initialization, frame-sampling procedure, candidate neighborhood, masking rules, and auxiliary-loss weight. Each of these three variants maintains its own EMA teacher using the same update rule. Evaluation follows Section~\ref{sec:experimental-setup}.

\begin{table}[t]
\centering
\small
\caption{Relation target comparisons under clean and degraded observations. All degraded is the equal-weight average across the nine degraded conditions, excluding Clean. Bold indicates the highest available score in each column.}
\label{tab:target-ablations}
\begin{tabular*}{\columnwidth}{@{\extracolsep{\fill}}lrrrr@{}}
\hline
Variant & \multicolumn{2}{c}{Clean} & \multicolumn{2}{c}{All degraded} \\
 & SR $\uparrow$ & nDTW $\uparrow$ & SR $\uparrow$ & nDTW $\uparrow$ \\
\hline
Action-only & 36.71 & 9.54 & 35.75 & 9.44 \\
One-hot & 37.57 & 9.48 & \textbf{36.86} & 9.44 \\
Smooth & 35.30 & 9.57 & 34.50 & 9.41 \\
\textbf{AmbiCo} & \textbf{38.19} & \textbf{10.01} & 36.85 & \textbf{9.91} \\
\hline
\end{tabular*}
\end{table}
\paragraph{Trajectory alignment and endpoint success.}
AmbiCo obtains the highest Clean SR (38.19\%) and nDTW (10.01) among the four variants. Its Clean nDTW exceeds Action-only, One-hot, and Smooth by 0.47, 0.53, and 0.44 points, respectively. Across the nine degraded conditions, AmbiCo achieves an average nDTW of 9.91, exceeding Action-only and One-hot by 0.47 points each. Its average SR is 36.85\%, which is 1.10 percentage points higher than Action-only and 0.01 percentage points lower than One-hot. Relative to Smooth, AmbiCo improves average SR by 2.35 percentage points and average nDTW by 0.50 points under degradation. These nDTW differences are consistent with the intended benefit of retaining alternative correspondence candidates and their relative support for auxiliary supervision. Under degraded observations, the nearly equal SR of AmbiCo and One-hot places their main observed difference in trajectory alignment.

\begin{figure*}[t]
\centering
\includegraphics[width=0.90\textwidth]{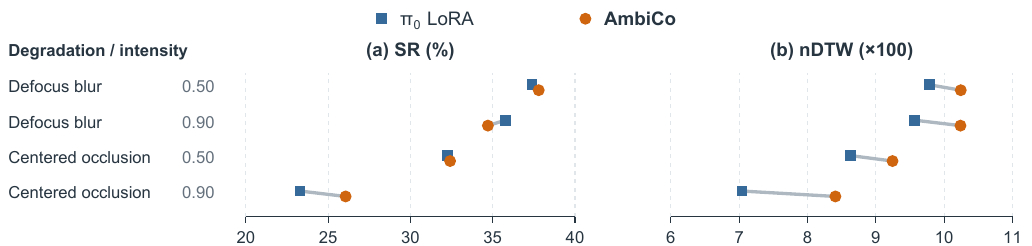}
\caption{SR and nDTW under four unseen-degradation conditions. Gray segments connect the methods within each condition.}
\label{fig:ood-comparison}
\end{figure*}

\begin{figure*}[t]
\centering
\includegraphics[width=0.72\textwidth]{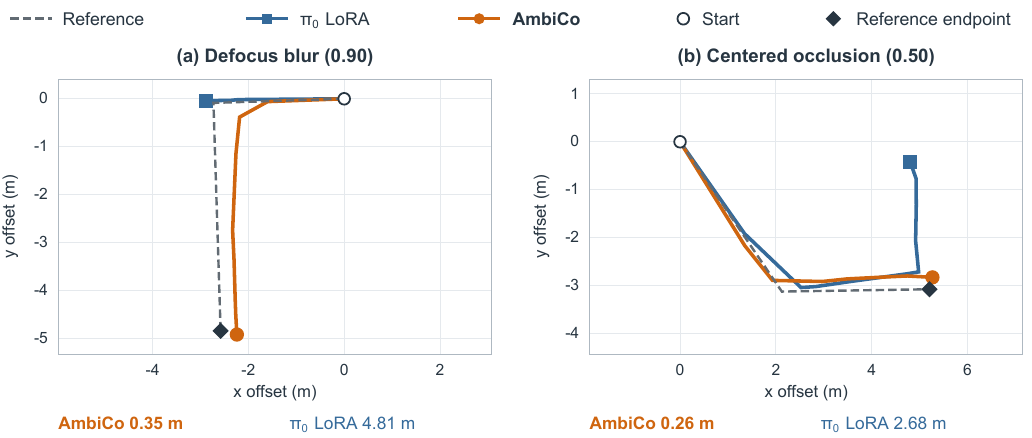}
\caption{Paired trajectories on two hard episodes with turns. Each panel compares the same episode and degradation. Scored $x$--$y$ trajectories are relative to the reference start and use equal spatial scales; labels give three-dimensional endpoint errors.}
\label{fig:ood-trajectories}
\end{figure*}

\begin{table}[t]
\centering
\small
\caption{Three-seed results (mean $\pm$ sample SD). SR is in percent; nDTW is scaled by 100. Degraded averages nine conditions. $\Delta$ summarizes same-seed AmbiCo-minus-$\pi_0$ LoRA differences; SR differences are percentage points.}
\label{tab:seed-stability}
\begin{tabular*}{\columnwidth}{@{\extracolsep{\fill}}l@{~}r@{~}r@{~}r@{}}
\hline
Metric & $\pi_0$ LoRA & AmbiCo & $\Delta$ \\
\hline
Clean SR & $37.60\pm0.57$ & $38.00\pm0.76$ & $+0.40\pm0.38$ \\
Clean nDTW & $9.74\pm0.10$ & $9.97\pm0.04$ & $+0.23\pm0.08$ \\
Degraded SR & $36.64\pm0.39$ & $36.86\pm0.36$ & $+0.22\pm0.04$ \\
Degraded nDTW & $9.61\pm0.05$ & $9.82\pm0.09$ & $+0.21\pm0.12$ \\
\hline
\end{tabular*}
\end{table}

\subsection{Reliability and Behavior under Degradation}
\label{sec:degradation-behavior}
Figure~\ref{fig:degradation-intensity} shows performance across degradation intensities and relative to each method's Clean reference.

\paragraph{Performance across intensities.}
AmbiCo improves nDTW over $\pi_0$ LoRA in all nine conditions by 0.18--0.53 points and SR in six. Under low light, its SR gains increase from 0.32 to 0.77 and 1.11 percentage points at intensities $0.50$, $0.75$, and $0.90$. SR differences change sign across motion-blur and low-light-noise intensities.

\paragraph{Changes relative to Clean.}
Across the nine degraded conditions, average nDTW decreases from Clean by 0.10 points for AmbiCo versus 0.18 for $\pi_0$ LoRA; SR decreases by 1.34 versus 0.76 percentage points. AmbiCo retains higher degraded scores, with a smaller nDTW decrease but a larger SR decrease relative to its own Clean reference.

\paragraph{Stability across random seeds.}
Table~\ref{tab:seed-stability} reports three training seeds per method, with nine-condition means computed before cross-seed aggregation. AmbiCo improves both metrics under Clean and on average under degradation in all three seeds. Degraded SR gains span 0.18--0.26 percentage points and nDTW gains 0.12--0.35 points.

\subsection{Generalization to Unseen Degradations}
\label{sec:unseen-degradations}
\paragraph{Evaluation setup.}
We evaluate out-of-distribution (OOD) performance on two degradation types excluded from the task-specific fine-tuning mixture: defocus blur and centered occlusion. Each is evaluated at intensities $0.50$ and $0.90$, with corruption applied to both current and reference images. We compare AmbiCo with $\pi_0$ LoRA on the same 9,358 test episodes per condition, following the metrics in Section~\ref{sec:experimental-setup}. Aggregate OOD scores average the four conditions equally.

\paragraph{Performance on unseen degradations.}
Figure~\ref{fig:ood-comparison} compares the two methods across the four conditions. AmbiCo achieves an average SR of 32.74\% and an average nDTW of 9.53, compared with 32.17\% and 8.76 for $\pi_0$ LoRA, improving the two metrics by 0.57 percentage points and 0.78 points, respectively. It achieves higher nDTW in all four conditions, with gains ranging from 0.46 to 1.37 points, and higher SR in three of the four conditions.

\paragraph{Behavior across degradation types.}
The largest SR gain occurs under centered occlusion at intensity $0.90$: AmbiCo reaches 26.06\% SR versus 23.30\% for $\pi_0$ LoRA, a gain of 2.77 percentage points, while nDTW increases from 7.04 to 8.41. Under defocus blur at intensity $0.90$, AmbiCo achieves higher nDTW (10.24 versus 9.57) but lower SR (34.71\% versus 35.77\%). These results extend the observed trajectory-alignment advantage to both tested unseen degradation types, while success-rate gains depend on the type and intensity of degradation.

\paragraph{Paired trajectory examples.}
Figure~\ref{fig:ood-trajectories} compares two hard episodes requiring turns. AmbiCo succeeds in both, reducing the endpoint error from $4.81$ to $0.35\,\mathrm{m}$ under defocus blur ($0.90$) and from $2.68$ to $0.26\,\mathrm{m}$ under centered occlusion ($0.50$).

\section{Conclusion}
We presented AmbiCo for indoor UAV vision-language-action control under unreliable visual observations. Inspired by biological probabilistic perception, AmbiCo preserves local cross-frame correspondence candidates and their relative support in distributional targets, which supervise shared representations jointly with the action objective. We also introduced a training and evaluation protocol covering low light, motion blur, and low-light noise. Across the nine degraded conditions, AmbiCo achieves 36.85\% SR and 9.91 nDTW on average, outperforming Seq2Seq, CMA, OpenVLA, and $\pi_0$ LoRA on both metrics. Its mean nDTW is also the highest across all five methods for each degradation type, and it exceeds $\pi_0$ LoRA on both metrics under Clean. These results support the use of local correspondence distributions as auxiliary supervision for learning control from ambiguous visual evidence.

\section*{LLM Usage Statement}
OpenAI ChatGPT/GPT and Codex, Alibaba Qwen, Moonshot Kimi, and DeepSeek were used for reviewer-style feedback and to assist in drafting, editing, or refining content across writing, related work and citations, code and implementation, experiment design, execution and analysis, figures, data preparation and annotation, and research ideas, hypotheses and conclusions. The authors take full responsibility for all submitted content.

{\small\bibliographystyle{ieeenat_fullname}\bibliography{main}}
\end{document}